\documentclass[letterpaper, 10 pt, conference]{ieeeconf}  

\IEEEoverridecommandlockouts                              

\usepackage{graphics} 
\usepackage{epsfig} 
\usepackage{mathptmx} 
\usepackage{times} 
\usepackage{amsmath} 
\usepackage{amssymb}  
\usepackage{multirow}
\usepackage{xspace}
\usepackage{xcolor}
\usepackage[ruled,vlined]{algorithm2e}

\title{Visual Autoregressive Modeling Through Online Multi-Scale Preference Optimization for Low-Level Image Perception}

\author{Ziqi Zhou$^{1}$, Jiamian Wang$^{1}$, Chen Qiu$^{2}$, Chaithanya Kumar Mummadi$^{2}$, Qi Yu$^{1,3*}$, Zhiqiang Tao$^{1}$\\
$^1$Rochester Institute of Technology, $^2$Bosch Center for Artificial Intelligence, $^3$Amazon\\
\thanks{*Work not related to Amazon.}
}

\makeatletter
\DeclareRobustCommand\onedot{\futurelet\@let@token\@onedot}
\def\@onedot{\ifx\@let@token.\else.\null\fi\xspace}

\def\eg{\emph{e.g}\onedot} 
\def\ie{\emph{i.e}\onedot} 
 
 \def\vs{\emph{vs}\onedot}

\makeatother

\begin{document}

\maketitle
\thispagestyle{empty}
\pagestyle{empty}

\begin{abstract}
Robotic systems depend on accurate visual perception (\eg, depth estimation, surface normal prediction, and canny detection) for navigation, manipulation, and scene understanding. Performing these diverse tasks with a single model is desirable for resource-constrained robotic platforms, yet most approaches rely on task-specific architectures. Visual Autoregressive (VAR) models offer fast, parallel-friendly generation through next-scale prediction but remain underexplored for perception. We introduce \textbf{Perception-VAR}, a VAR-based framework that bridges generative modeling and perceptual understanding for robotic vision. We enhance image-conditioned generation with multi-scale DINOv2 conditioning to capture contextual semantics and geometric consistency across scales. To further align generation with perception, we develop a novel online multi-scale direct preference optimization algorithm that computes region-global rewards based on uncertainty at intermediate and final decoding scales, thereby imposing supervision on structurally ambiguous regions. This transforms preference learning into a process-aware refinement that progressively improves structural alignment throughout autoregressive decoding. Extensive experiments across depth estimation, surface normal prediction, and canny detection demonstrate that Perception-VAR consistently outperforms existing autoregressive approaches while offering favorable inference efficiency, demonstrating promise for real-time robotic perception.
\end{abstract}
\section{Introduction}

Autonomous robots require robust visual perception for real-world deployment~\cite{qiu2025mac,liu2025manipulation}. Depth estimation enables obstacle avoidance and 3D mapping~\cite{wofk2023videpth}; surface normal prediction supports terrain traversability analysis and grasp planning~\cite{ruetz2022ftm,bae2024surface}; and edge detection aids object boundary reasoning for manipulation. Current robotic perception pipelines typically rely on task-specific models, increasing computational overhead on resource-constrained platforms. A unified model that handles multiple perception tasks efficiently is highly desirable.

Visual autoregressive models (VAR)~\cite{tian2024visual} have achieved remarkable success in image generation by predicting each subsequent scale from coarse to fine and have been extended to understanding and editing~\cite{zhuang2025vargpt}. Crucially, VAR's next-scale prediction decodes all tokens at each scale in parallel, requiring only $K$ forward passes for $K$ scales---far fewer iterations than diffusion models---making it attractive for latency-sensitive robotic applications. Yet its potential for low-level image perception~\cite{qu2025visual} remains under-explored.

\begin{figure}[t]
\centering
\includegraphics[width=\linewidth]{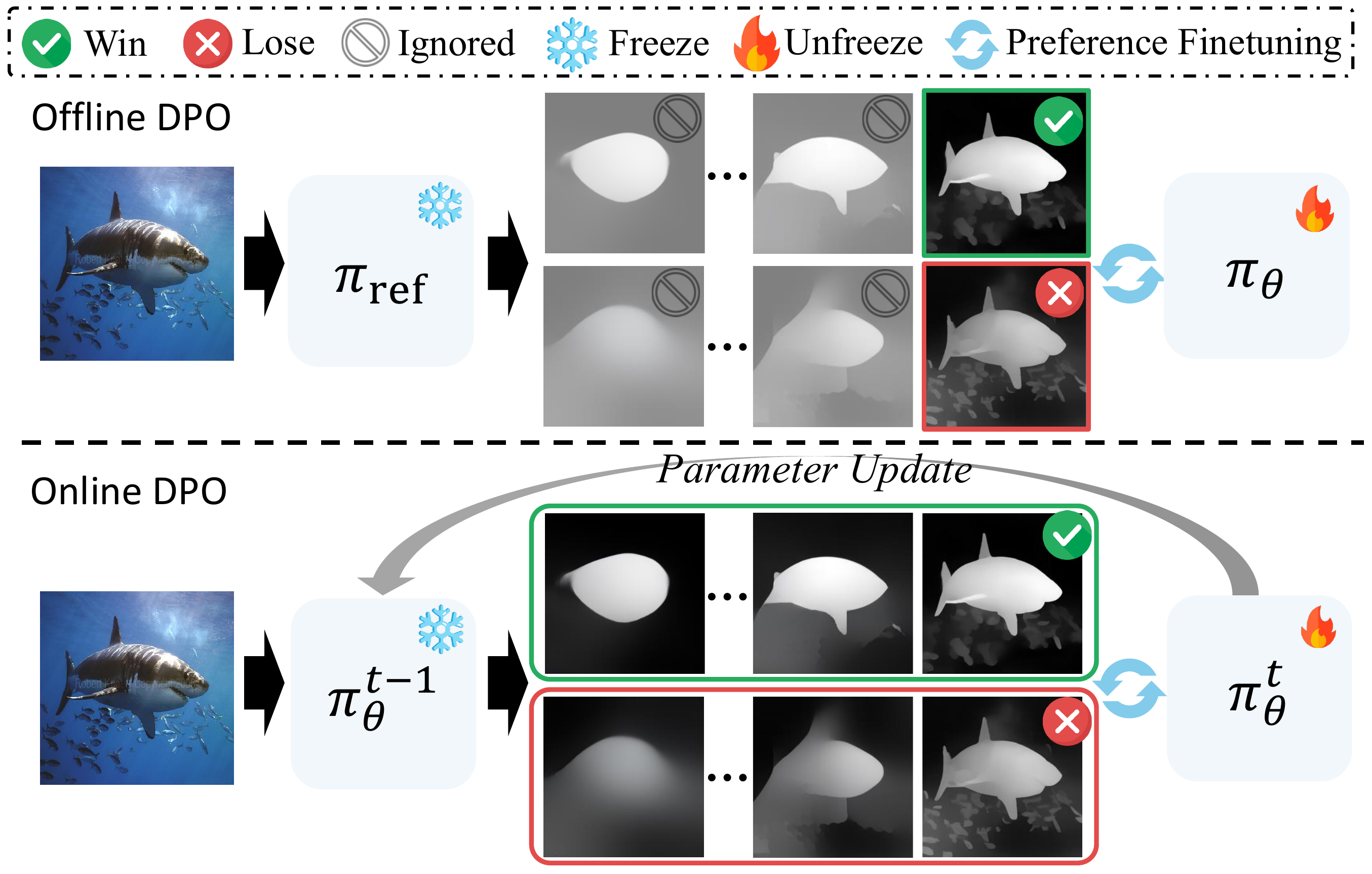}
\caption{Offline DPO corrects only the final output with a frozen reference, causing early-scale errors to persist. The proposed online multi-scale DPO refines the full decoding trajectory over scales and updates the reference model at different training stages, preventing early error accumulation.}
\label{fig:ms_dpo}
\end{figure}

Existing attempts to adapt VAR for perception focus on masking~\cite{chen2025autoregressive} or teacher forcing~\cite{li2024controlvar}, but fall short in two aspects: (1)~\emph{Architectural Design}: perception tasks demand a strong visual encoder for the conditioned image, yet the default VQGAN tokenizer is optimized for reconstruction and fails to capture high-level semantics~\cite{wang2024image}, making it ill-suited for contextual understanding. (2)~\emph{Optimization Objective}: the standard token classification loss leads to reward misalignment for tasks with verifiable perception metrics (\eg, F1 score in canny detection, angular error in surface normal prediction~\cite{li2015depth}), and lacks visual coherence guidance at the patch or image level.

In this work, we redesign VAR for image perception by improving both the visual encoding and the optimization objective. We introduce Perception-VAR with a \emph{multi-scale semantic conditioning mechanism} that injects DINOv2~\cite{oquab2023dinov2} features into the VAR decoding pipeline, aligning semantic representations with the coarse-to-fine generation trajectory so that each scale receives appropriate structural and local detail. We then revisit the misalignment between the token-level generative loss and perception-oriented evaluation metrics. Since image perception tasks provide verifiable, metric-based rewards from ground-truth labels, we fine-tune Perception-VAR using direct preference optimization (DPO)~\cite{rafailov2023direct}, constructing preference signals from task-specific metrics (\eg, F1 for canny, angular error for normals), shifting the optimization target from token likelihood to perceptual quality.

Nevertheless, standard DPO ignores the multi-scale nature of VAR decoding: early scales establish global structure while later scales refine details (see Fig.~\ref{fig:ms_dpo}). Preferences computed solely from the final output fail to detect structural errors introduced at earlier stages, and a frozen reference model continues to generate trajectories with the same early-stage biases. We therefore develop a novel \textbf{online multi-scale DPO}: in each epoch, the model samples trajectories at different scales, computes region-global perceptual rewards using uncertainties, forms trajectory-level preference pairs, and updates the reference model online. This enables progressive correction of structural deviations at earlier stages while refining high-frequency details at later stages.

Our contributions are summarized as follows:
\begin{itemize}
    \item We introduce Perception-VAR, one of the first VAR frameworks for handling multiple image perception tasks, featuring a multi-scale DINOv2 conditioning module for multiple robotic vision perception tasks.

    \item We propose an \emph{online multi-scale DPO} algorithm where preferences are constructed from perception metrics at intermediate and final scales using region-global rewards, providing continuous trajectory-level feedback that improves early-stage structural predictions and refines later-stage details.

    \item Extensive experiments confirm consistent improvements across depth estimation, canny detection, and surface normal prediction on both ImageNet and real-world benchmarks, while maintaining favorable inference speed for latency-sensitive applications.
\end{itemize}

\section{Related Work}

\subsection{Visual Autoregressive Models}

Autoregressive (AR) image generators model the joint distribution of pixels or discrete tokens sequentially, and have recently matched or surpassed diffusion models in fidelity~\cite{sun2024autoregressive,tian2024visual,tanghart,li2025controlar,wang2025visual}. Scalable Transformer-based variants drive this progress: LlamaGen~\cite{sun2024autoregressive} re-purposes a LLaMA-style language architecture to predict image tokens, while VAR~\cite{tian2024visual} performs coarse-to-fine next-scale prediction of multi-resolution token maps, outperforming diffusion models at comparable scale.

Building on these advances, both diffusion and AR generators have been adapted to low-level structural perception tasks such as depth estimation and edge detection~\cite{wang2025mmgen,li2024controlvar,bai2024sequential}. MMGen~\cite{wang2025mmgen} unifies multiple modalities and perception tasks within a single diffusion backbone; on the AR side, LVM~\cite{bai2024sequential} achieves task-agnostic understanding via in-context visual prompting, while ControlVAR~\cite{li2024controlvar} jointly models image and pixel-level conditions for conditional generation. In contrast, we follow ControlAR~\cite{li2025controlar} and leverage a vision encoder to extract high-level features from the RGB input to condition the VAR for solving perception tasks. This encoder-conditioned VAR preserves the coarse-to-fine token hierarchy while decoupling perception from generation, producing sharper boundaries and more faithful structures. However, like other AR generators, it is still trained only with a likelihood-based objective, \ie predicting the next scale of the token map, without any mechanism to ensure that the generated structures match perceptual alignment. We believe that this narrow focus at the training objective contributes to the remaining structural shortcomings.

\subsection{Preference Optimization for Vision Generation}
Human alignment ensures that model outputs reflect qualities aligned with human expectations and preferences, which is made possible through preference optimization. Originally developed for large language models, preference optimization techniques such as RLHF~\cite{christiano2017deep,guo2025deepseek} and DPO~\cite{rafailov2023direct,sun2025structured} have shown great success in improving response quality by aligning outputs with human preferences without explicit reward modeling. Recent works in vision generative models adopt similar ideas to enhance perceptual alignment and task relevance~\cite{wallace2024diffusion,wang2025simplear}. Diffusion-DPO~\cite{wallace2024diffusion} trains text-to-image diffusion models with preference data, and SimpleAR~\cite{wang2025simplear} uses Group Relative Policy Optimization with CLIP-based rewards on human preference data to improve perceptual quality and prompt alignment. However, these methods target text--image semantic alignment and overlook structural consistency that is critical for perception tasks. To close this gap, we introduce DPO finetuning for the first time in the context of purely low-level perception alignment, guiding our encoder-conditioned VAR outputs toward structurally aligned quality. Moreover, we extend this approach to a multi-scale DPO framework, applying preference optimization at intermediate scales of VAR generation to ensure that outputs follow a coherent trajectory and prevent early geometric errors from propagating to later scales.

\section{Method}

\begin{figure*}[!t]
    \centering
    \includegraphics[width=0.95\linewidth]{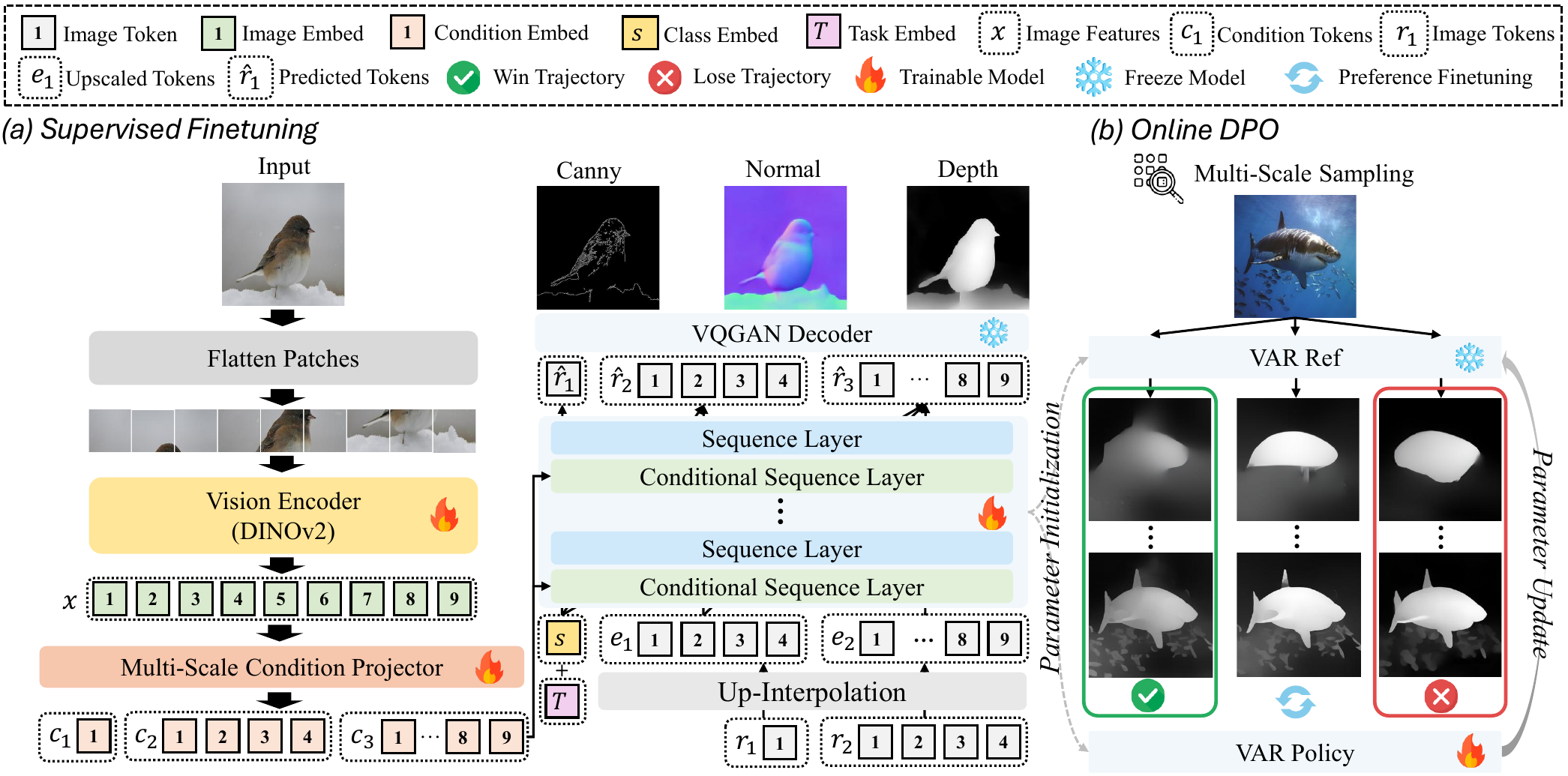}
    \caption{Overview of the proposed Perception VAR. (a) The model is first supervised training with multi-scale semantic conditioning from a DINOv2 encoder to enhance structural and contextual understanding. (b) We then apply online multi-scale DPO, where sampled multi-scale predictions are evaluated with region--global rewards to update both the policy and reference model for better perception alignment.}
    \label{fig:perp_var}
    \vspace{-1.2em}
\end{figure*}

\subsection{Preliminary: Visual Autoregressive Modeling}
Visual Autoregressive Modeling (VAR)~\cite{tian2024visual} redefines autoregressive image generation by replacing the traditional \emph{next-token prediction} approach with a \emph{next-scale prediction} strategy. In VAR, a multiscale VQGAN~\cite{esser2021taming} is adopted to encode an image into $K$ discrete token maps $R = (r_1, r_2, \dots, r_K)$ for $K$ different scales. The VAR model generates token maps in a coarse-to-fine manner. Specifically, it predicts \( r_k \) conditioned on all previously generated coarser-scale token maps \( (r_1, \dots, r_{k-1}) \). The joint distribution over all scales can be written as:
\begin{equation}
    p(R) = \prod_{k=1}^K p(r_k \mid r_{<k}, s),
\end{equation}
where $r_{<k} = (r_1, \dots, r_{k-1})$, and $s$ is the start token (\ie, class label embedding). The training objective of VAR is to minimize the negative log-likelihood across all scales:
\begin{equation}
    \mathcal{L}_{\text{VAR}} = - \sum_{k=1}^{K}\log p_{\theta}(r_k \mid r_{<k}, s),
    \label{eq:loss_ar}
\end{equation}
where $\theta$ represents the model parameters of the VAR autoregressive transformer. At inference time, the generation starts from a class conditional token $s$ and proceeds autoregressively to generate multi-scale token maps $(r_1, r_2, \dots, r_K)$. To this end, VAR progressively approximates the image feature map $f_k$ at scale $k$ as:
\begin{equation}
    f_k = \sum_{i=1}^{k} \text{up}_{h \times w}(r_i),
\end{equation}
where $\text{up}_{h \times w}(r_i)$ represents the operation that up-samples the token map $r_i$ to the resolution of $f_k$.
The final scale image feature map $f_K$ is passed through the VQGAN decoder $\mathcal{D}$ to produce the output image $y_K = \mathcal{D}(f_K)$.
VAR's inherent multi-scale design enforces visual coherence and supports fine-grained synthesis, making it a potential candidate for image perception tasks.
However, vanilla VAR only supports class-conditioned generation and cannot handle image-conditioned inputs, limiting its utility for image perception tasks. Next, we address this limitation by proposing a generative perception VAR that enables image-conditioned generation across diverse low-level vision tasks.

\subsection{Perception-VAR}
Recent controllable VAR models~\cite{li2024controlvar,mu2025editar} rely on VQGAN or VQVAE encoders to process conditional image inputs. However, these tokenizers are optimized for compression and pixel-level reconstruction, and often struggle to capture mid-level semantic structures crucial for perception tasks. To introduce stronger semantic priors into autoregressive modeling, we adopt DINOv2~\cite{oquab2023dinov2}, a self-supervised vision backbone that learns continuous feature representations and capture rich mid-level cues such as contours and textures. This is particularly beneficial for perception-oriented tasks, where structural understanding is critical. Concretely, we encode the input condition RGB image $X$ using DINOv2 to obtain flattened features $x = \mathcal{E}(X),$ where $\mathcal{E}$ denotes the DINOv2 encoder.

To support coarse-to-fine generation in VAR~\cite{tian2024visual}, we further project these features into multiscale conditional tokens aligned with each target resolution level. To be specific,  we first reshape the 1D feature sequence $x \in \mathbb{R}^{N \times C}$ to spatial format $x \in \mathbb{R}^{C \times H \times W}$, and project it into scale-specific conditional maps:
\begin{equation}
    c_k = \text{Interp}_k(\text{Conv}_k(x)), k = 1,2, \dots, K,
\end{equation}
where $\text{Conv}_k$ denotes the convolutional layer for scale $k$ and $\text{Interp}_k$ denotes area-based interpolation to resolution $h_k \times w_k$. This yields multi-scale condition tokens $(c_1, c_2, \dots, c_K )$, each aligned in resolution with the corresponding VAR token map $r_k$, enabling effective scale-wise conditioning.

To incorporate multiscale conditional tokens $(c_1, c_2, \dots, c_K)$ into VAR modeling, we follow ControlAR~\cite{li2025controlar} and extend the VAR transformer with conditional sequence layers. Unlike ControlAR, which flattens conditions into a single sequence, here we use a multi-scale projector to extract scale-wise conditional tokens. Each $c_k$ is first projected via an MLP:
\begin{equation}
    \tilde{c}_k = \text{MLP}(c_k),
\end{equation}
where $\tilde{c}_k$ has the same spatial shape and embedding dimension as the corresponding input image token map $e_k$. The $e_k$ is obtained by up-interpolating $r_k$ -- the token map from $k$-th scale -- to match the spatial resolution of the $k+1$-th scale. This up-interpolation step ensures that all scale tokens can be processed in parallel during VAR training~\cite{tian2024visual}, enabling efficient multi-scale autoregressive modeling.
The $e_k$ and $c_k$ are then fused through element-wise addition:
\begin{equation}
    \tilde{e}_k = e_k + \tilde{c}_k,
\end{equation}
where the fusion is performed based on positional alignment. The fused token $\tilde{e}_k$ serves as input to conditional sequence layers. To enhance the impact of conditioning, we replace three intermediate Transformer layers in the VAR decoder with these conditional layers at each scale. In addition, to guide the model in generating task-specific perception maps, we introduce a task label embedding $T$, which is added to the class embedding $s$ to form the start token. This fused embedding encodes both task and category priors at the beginning of generation.  We supervised fine-tuning Perception-VAR following the VAR~\cite{tian2024visual} pipeline using block-wise attention masking to restrict token interactions to local regions, enabling efficient multi-scale autoregressive modeling. The training objective is the standard negative log-likelihood loss (Eq.~\eqref{eq:loss_ar}). We train the model jointly on three perception tasks: depth estimation, canny detection, and surface normal prediction. The overall architecture of Perception-VAR is illustrated in Fig.~\ref{fig:perp_var}.

\begin{figure}
    \centering      \includegraphics[width=0.45\textwidth]{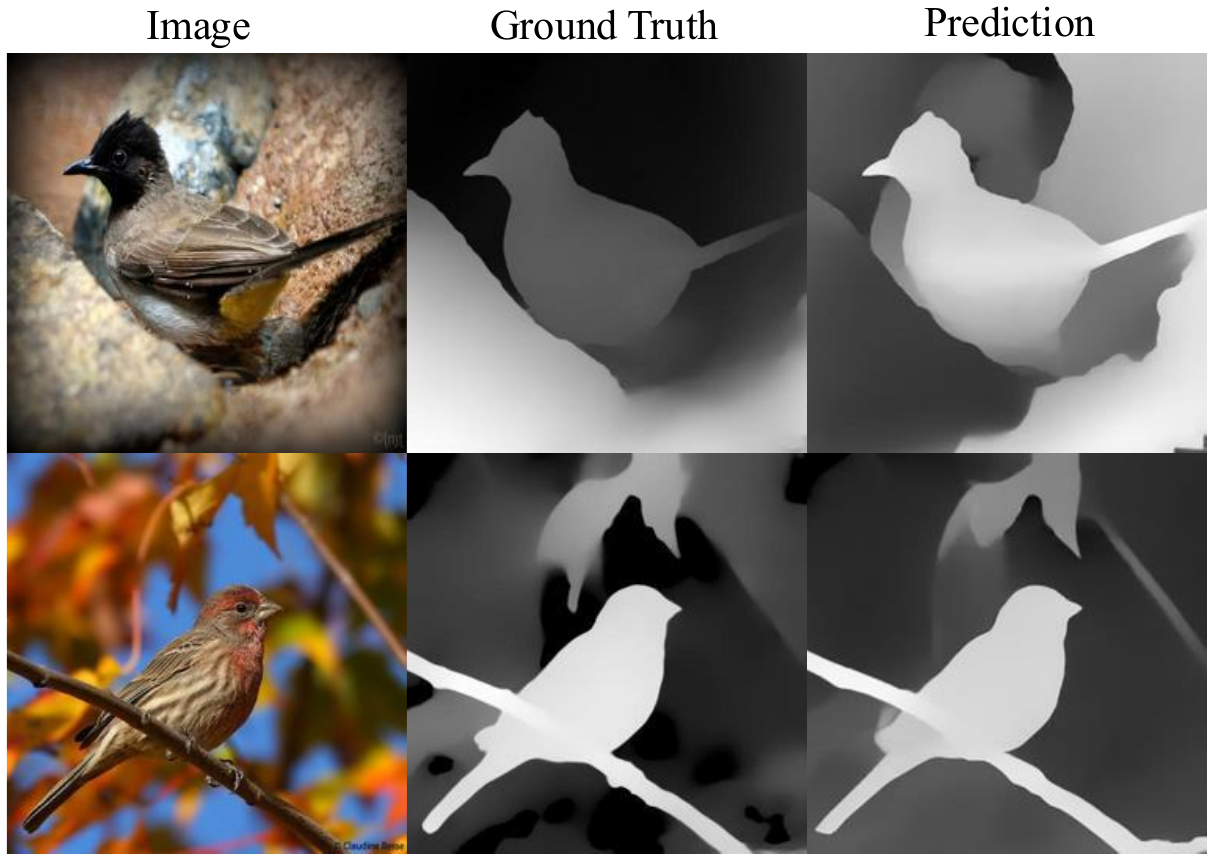}
      \caption{Failure cases in depth estimation.}
      \label{fig:fail_exp}
      \vspace{-1em}
\end{figure}
\subsection{Preference Learning for Perception-VAR}
Although our multi-scale image-conditional framework enhances vanilla VAR and yields notable gains, certain limitations remain. The model often lacks spatial precision and fine-grained detail -- \eg, depth predictions may reverse foreground-background relationships or miss subtle background structures (Fig.~\ref{fig:fail_exp}). Moreover, it has no mechanism to favor perceptually better outputs when multiple plausible generations exist, an issue amplified by stochastic token sampling in visually ambiguous regions.

To address this, we incorporate Direct Preference Optimization (DPO)~\cite{rafailov2023direct} to fine-tune the model toward perceptually preferred predictions, following recent advances in image-level preference learning~\cite{wallace2024diffusion,wang2025simplear}. Unlike text-to-image DPO, our preferences are derived from task-specific perceptual metrics comparing predictions against ground truth.
Given an input image $X$, we stochastically sample $n$ final predictions $\{y_K^1, \dots, y_K^n\}$ from the fine-tuned model $\pi_\theta$, and select the winner and loser by:
\begin{equation}
\resizebox{0.9\columnwidth}{!}{$
    y^{\text{win}}_K = \arg\max_i s(y^i_K, y^{\text{GT}}_K), \quad
    y^{\text{lose}}_K = \arg\min_i s(y^i_K, y^{\text{GT}}_K),
    $}
\end{equation}
where $s(\cdot, \cdot)$ measures perceptual similarity to ground truth $y^{\text{GT}}_K$.
These preference pairs $(X, y^{\text{win}}_K, y^{\text{lose}}_K)$ are used to optimize:
\begin{equation}
\resizebox{0.9\columnwidth}{!}{$
\mathcal{L}_{\text{DPO}} = - \log \sigma \!\left(
\beta \!\left[
\log \frac{\pi_\theta(y^{\text{win}}_K \mid X)}{\pi_{\text{ref}}(y^{\text{win}}_K \mid X)}
- \log \frac{\pi_\theta(y^{\text{lose}}_K \mid X)}{\pi_{\text{ref}}(y^{\text{lose}}_K \mid X)}
\right]\!\right),
$}
\label{eq:loss_dpo}
\end{equation}
where $\pi_{\theta}$ is the learnable policy, $\pi_{\text{ref}}$ is a frozen reference initialized from the same SFT checkpoint, and $\beta$ controls the strength of preference alignment.
Since vanilla DPO supervises only the final scale and ignores intermediate predictions crucial for VAR, we further extend it to a multi-scale preference optimization framework that introduces hierarchical supervision across all decoding stages.

\begin{algorithm}[t]
\small
\caption{Online Multi-Scale DPO}
\label{alg:epoch_online_ms_dpo}
\SetKwInput{KwInput}{Input}
\SetKwInput{KwOutput}{Output}
\KwInput{Dataset $\mathcal{D}$, policy $\pi_\theta$, traj.\ per sample $n$, scales $\mathcal{K}_{\text{mid}}$, weights $\lambda,\delta$, lr $\eta$}
\KwOutput{Updated policy $\pi_\theta$}
\BlankLine

\For{epoch $=1,2,\dots$}{
  $\pi_{\text{ref}} \leftarrow \pi_\theta$; $\mathcal{D}_{\text{online}}\leftarrow\emptyset$ \tcp*{freeze \& buffer}
  \For{each $(X, y^{\text{GT}})\in\mathcal{D}$}{
    \For{$i=1\dots n$}{
      Sample trajectory $\tau^{i}=\{y^{i}_1,\dots,y^{i}_K\}$ from $\pi_{\text{ref}}(X)$\;
    }
    \For{each scale $k$}{
      Compute $\hat{U}_k$ by pixel-variance over $\{y^{i}_k\}_{i=1}^n$\;
      $s^{\text{reg}}_k(i) = \sum_{} \hat{U}_k \cdot\, s\!\left(y^{i}_k, y^{\text{GT}}_k\right)$\;
      $R_k(i)=(1-\lambda)\,s^{\text{all}}_k(i)+\lambda\,s^{\text{reg}}_k(i)$\;
    }
    $R(\tau^{i})=\dfrac{(1-\delta)}{|\mathcal{K}_{\text{mid}}|}\!\sum_{k\in\mathcal{K}_{\text{mid}}}R_k(i)+\delta\,R_K(i)$\;
    $\tau^{\text{win}}=\arg\max_i R(\tau^{i})$\;
    $\tau^{\text{lose}}=\arg\min_i R(\tau^{i})$\;
    Append $\big(X,\, y^{\text{win}}_K,\, y^{\text{lose}}_K\big)$ to $\mathcal{D}_{\text{online}}$
  }
  \For{each minibatch $\mathcal{B}\in \mathcal{D}_{\text{online}}$}{
    Compute $\mathcal{L}_{\text{DPO}}$ on $\mathcal{B}$ (Eq.~\ref{eq:loss_dpo}); \quad
    $\pi_\theta \leftarrow \pi_\theta - \eta\nabla_\theta \mathcal{L}_{\text{DPO}}$\;
  }
}
\end{algorithm}

\subsection{Online Multi-Scale Preference Optimization}

\noindent\textbf{Online Trajectory Sampling.}
Vanilla DPO supervises only the final scale and therefore overlooks the formative role of intermediate scales that determine global layout and structural coherence. Errors arising at these stages often propagate through the autoregressive decoding process and lead to structural inconsistencies in the final prediction. To address this, we propose an \textbf{Online Multi-Scale DPO} framework that integrates preference learning directly into the generation loop and provides continuous perceptual feedback across scales. Unlike offline DPO approaches relying on a fixed preference dataset, our method constructs preferences \emph{on the fly}. At each iteration, the frozen reference model $\pi_{\text{ref}}$ samples multiple multi-scale trajectories $\tau^{i} = \{y^i_1,\dots,y^i_K\}$ conditioned on the same input $X$.

\noindent\textbf{Scale-Wise Region--Global Reward.} For each scale $k$, we compute an \emph{adaptive region--global perceptual reward} $R_k(i)$. This reward balances global perceptual similarity with region-sensitive scoring derived from variability among sampled trajectories. A region-sensitive weighting map $\hat{U}_k$ is computed from pixel-wise variance across predictions at scale $k$ and normalized to a soft weighting map. The regional reward is defined as:
\begin{equation}
s^{\text{reg}}_k(i) = \sum \hat{U}_k \cdot s(y^{i}_k, y^{\text{GT}}_k),
\label{eq:region_reward}
\end{equation}
and the final scale-specific reward is:
\begin{equation}
R_k(i) = (1-\lambda)\, s^{\text{all}}_k(i) + \lambda\, s^{\text{reg}}_k(i),\quad \lambda \in [0,1],
\label{eq:global_region_balance}
\end{equation}
where $s^{\text{all}}_k(i)$ measures global perceptual similarity to the ground truth at scale $k$.

\noindent\textbf{Online Trajectory Preference Updating.}
To obtain trajectory-level feedback, we aggregate multi-scale rewards into a single trajectory score:
\begin{equation}
\resizebox{0.85\columnwidth}{!}{$
R(\tau^{i}) =
\frac{(1-\delta)}{|\mathcal{K}_{\text{mid}}|}
\sum_{k \in \mathcal{K}_{\text{mid}}} R_k(i)
+ \delta\, R_K(i),\quad \delta \in [0,1],
$}
\label{eq:traj_reward}
\end{equation}
where $\mathcal{K}_{\text{mid}}$ denotes intermediate scales and $\delta$ balances intermediate and final rewards. All sampled trajectories are ranked by $R(\tau^{i})$, and we select:
\begin{equation}
\resizebox{0.85\columnwidth}{!}{$
\tau^{\text{win}} = \arg\max_i R(\tau^{i}),\qquad
\tau^{\text{lose}} = \arg\min_i R(\tau^{i}),
$}
\end{equation}
whose final-scale predictions $y^{\text{win}}_K$ and $y^{\text{lose}}_K$ form the preference pair. The policy model $\pi_\theta$ is optimized using the DPO objective (Eq.~\ref{eq:loss_dpo}). After each epoch, the updated $\pi_\theta$ replaces $\pi_{\text{ref}}$, forming a closed online loop. This continual sampling--ranking--optimization process enables Perception-VAR to progressively refine both intermediate and final predictions, achieving stronger structural consistency and perceptual alignment through trajectory-level feedback rather than a static preference dataset. The overall training procedure is summarized in Algorithm~\ref{alg:epoch_online_ms_dpo}.

\begin{table*}[t]
\centering
\caption{Comparison on depth estimation and surface normal prediction across different methods. Metrics for depth estimation: $\delta_1$, $\delta_2$, $\delta_3$ (higher is better), AbsRel, RMSE, and RMSE log (lower is better). Metrics for normal prediction: Mean Angular Error (Mean), Median Angular Error (Med), and angle thresholds (lower is better for Mean/Med; higher is better for thresholds).}
\label{tab:depth_normal_combined}
\setlength\tabcolsep{2pt}
\renewcommand{\arraystretch}{1.1}
\resizebox{0.95\textwidth}{!}{
\begin{tabular}{ll|cccccc|ccccc}
\hline
\multirow{2}{*}{Method} & \multirow{2}{*}{Backbone} &
\multicolumn{6}{c|}{\textbf{Depth Estimation}} &
\multicolumn{5}{c}{\textbf{Surface Normal Prediction}} \\
\cline{3-13}
& & $\delta_1\uparrow$ & $\delta_2\uparrow$ & $\delta_3\uparrow$ & AbsRel $\downarrow$ & RMSE $\downarrow$ & RMSE$_{\textup{log}}$ $\downarrow$ & Mean $\downarrow$ & Med $\downarrow$ & $11.25^\circ\uparrow$ & $22.5^\circ\uparrow$ & $30^\circ\uparrow$ \\
\hline
LVM~\cite{bai2024sequential} & LLaMA & 0.470 & 0.661 & 0.762 & 0.963 & 45.284 & 0.762 & 23.72 & 20.08 & 32.17 & 58.97 & 72.04 \\
\hline
ControlVAR~\cite{li2024controlvar} & VAR-$d16$ & 0.260 & 0.423 & 0.533 & 1.833 & 84.090 & 1.416 & 28.54 & 25.51 & 20.38 & 48.17 & 62.34 \\
Perception-VAR & VAR-$d16$ & 0.396 & 0.618 & 0.742 & 0.735 & 46.196 & 0.754 & 22.66 & 18.95 & 35.04 & 63.63 & 74.78 \\
\quad+ Offline DPO & VAR-$d16$ & 0.471 & 0.682 & 0.791 & 0.714 & 40.102 & \textbf{0.676} & 21.59 & 17.66 & 36.61 & 65.72 & 76.70 \\
\quad+ Online DPO & VAR-$d16$ & \textbf{0.504} & \textbf{0.697} & \textbf{0.796} & \textbf{0.686} & \textbf{37.847} & 0.681 & \textbf{18.76} & \textbf{15.72} & \textbf{40.47} & \textbf{71.47} & \textbf{82.14} \\
\hline
ControlVAR~\cite{li2024controlvar} & VAR-$d20$ & 0.272 & 0.447 & 0.563 & 1.910 & 80.862 & 1.038 & 28.59 & 25.57 & 20.29 & 48.23 & 62.37 \\
Perception-VAR & VAR-$d20$ & 0.411 & 0.627 & 0.746 & 0.727 & 45.208 & 0.751 & 21.94 & 18.21 & 36.97 & 65.41 & 76.15 \\
\quad+ Offline DPO & VAR-$d20$ & 0.472 & 0.692 & 0.793 & 0.686 & 39.246 & 0.675 & 21.01 & 17.13 & 38.72 & 67.21 & 77.73 \\
\quad+ Online DPO & VAR-$d20$ & \textbf{0.520} & \textbf{0.713} & \textbf{0.804} & \textbf{0.671} & \textbf{36.178} & \textbf{0.654} & \textbf{18.67} &  \textbf{15.47} & \textbf{42.18} & \textbf{72.04} & \textbf{82.19} \\
\hline
\end{tabular}
}
\vspace{-1em}
\end{table*}

\section{Experiment}
We evaluate Perception-VAR across three low-level perception tasks---depth estimation, canny detection, and surface normal prediction---on ImageNet~\cite{deng2009imagenet} and four real-world benchmarks~\cite{dai2017scannet,silberman2012indoor,vasiljevic2019diode,koch2020comparison}.
\subsection{Experiment Settings}

\textbf{Datasets and Tasks.}
We conduct large-scale experiments on ImageNet~\cite{deng2009imagenet} across three perception tasks: depth estimation~\cite{ranftl2020towards}, canny detection~\cite{canny1986computational}, and surface normal prediction~\cite{vasiljevic2019diode}, using pixel-level annotations from ControlVAR~\cite{li2024controlvar}.
We train on the ImageNet training split and evaluate on the validation split.
For real-world generalizability, we further evaluate on ScanNet~\cite{dai2017scannet} and NYUv2~\cite{silberman2012indoor} for depth, and DIODE~\cite{vasiljevic2019diode} and IBIMS~\cite{koch2020comparison} for normals.

\noindent\textbf{Evaluation Metrics.} For \emph{depth}, we report threshold accuracy ($\delta_1$, $\delta_2$, $\delta_3$), AbsRel, RMSE, and RMSE$_{\textup{log}}$~\cite{yang2024depth}. For \emph{surface normals}, we measure mean/median angular error and accuracy under $11.25^\circ$, $22.5^\circ$, and $30^\circ$~\cite{bae2024rethinking}. For \emph{canny detection}, we use precision, recall, and F1.

\noindent\textbf{Compared Methods.} We compare against ControlVAR~\cite{li2024controlvar} (next-scale prediction with teacher forcing) and LVM~\cite{bai2024sequential} (in-context prompting over visual tokens).

\noindent\textbf{Implementation Details.} We use DINOv2-s~\cite{oquab2023dinov2} for RGB inputs following ControlAR~\cite{li2025controlar}. Perception maps use the multi-scale VQGAN tokenizer from VAR~\cite{tian2024visual}, with backbone initialized from VAR-$d16$/$d20$. SFT: 20 epochs, AdamW (lr $1\mathrm{e}{-4}$, wd $2\mathrm{e}{-2}$). Vanilla DPO: 5 epochs, lr $5\mathrm{e}{-6}$, $\beta{=}0.1$, using $\delta_1$ for depth, F1 for edges, $11.25^\circ$ for normals. Online DPO: reference updated each epoch, 4 trajectories per input, rewards at scales 6, 8, and final, $\lambda{=}0.5$, $\delta{=}0.6$. All models use batch size 256, $256{\times}256$ resolution, top-$k{=}900$, top-$p{=}0.96$.

\subsection{Results on ImageNet}
\textbf{Depth Estimation.} Table~\ref{tab:depth_normal_combined} shows that Perception-VAR substantially improves over ControlVAR on both VAR-$d16$ and VAR-$d20$. With VAR-$d16$, $\delta_1$ rises from 0.260 to 0.396 and AbsRel drops from 1.833 to 0.735, demonstrating the effectiveness of DINOv2-based semantic conditioning. Offline DPO further refines the final-scale prediction ($\delta_1{=}0.471$, RMSE${=}40.102$), but its improvement is limited by relying solely on the last scale. In contrast, our online multi-scale DPO, which updates the reference model and incorporates preferences from scales 6, 8, and the final scale, delivers the best performance ($\delta_1{=}0.504$, AbsRel${=}0.686$, RMSE${=}37.847$). The same trend holds for VAR-$d20$, where our online multi-scale variant achieves the highest accuracy ($\delta_1{=}0.520$) and lowest RMSE (36.178). These results highlight that online preference learning with multi-scale trajectory supervision consistently corrects early-scale geometric errors that offline DPO cannot address.

\noindent\textbf{Surface Normal Prediction.} A similar pattern is observed for surface normals (Table~\ref{tab:depth_normal_combined}). Perception-VAR notably reduces the VAR-$d16$ mean error from 28.54 to 22.66 and improves $30^\circ$ accuracy from 62.34\% to 74.78\%. Offline DPO provides modest gains (Mean${=}21.59$), but lacks intermediate-scale feedback. Our online multi-scale DPO achieves the strongest results by enforcing preference alignment along the generation trajectory, reaching Mean${=}18.76$ and $30^\circ$ accuracy of 82.14\%, outperforming both ControlVAR and LVM. The VAR-$d20$ results show the same progression, with our method obtaining the lowest error (18.67) and highest angular thresholds (up to 82.19\%). Overall, online multi-scale preference learning yields more stable and structurally consistent geometry compared to final-scale-only optimization.

\begin{table}[t]
\centering
\caption{Comparison on canny detection across different methods.}
\label{tab:canny_detection}
\setlength\tabcolsep{2.5pt}
\renewcommand{\arraystretch}{1.1}
\resizebox{0.9\columnwidth}{!}{
\begin{tabular}{ll|ccc}
\hline
Method & Backbone & Prec. $\uparrow$ & Recall $\uparrow$ & F1 $\uparrow$ \\
\hline
ControlVAR~\cite{li2024controlvar} & VAR-$d16$ & 23.05 & 17.36 & 17.64 \\
Perception-VAR & VAR-$d16$ & 42.25 & 42.05 & 41.86 \\
\quad+ Offline DPO & VAR-$d16$ & \textbf{42.55} & 42.22 & 42.25 \\
\quad+ Online DPO & VAR-$d16$ & 41.21 & \textbf{71.15} & \textbf{52.15} \\
\hline
ControlVAR~\cite{li2024controlvar} & VAR-$d20$ & 23.45 & 14.91 & 16.47 \\
Perception-VAR & VAR-$d20$ & 42.61 & 42.43 & 42.24 \\
\quad+ Offline DPO & VAR-$d20$ & 42.86 & 42.68 & 42.52 \\
\quad+ Online DPO & VAR-$d20$ & \textbf{42.98} & \textbf{71.33} & \textbf{53.60} \\
\hline
\end{tabular}
}
\vspace{-0.5em}
\end{table}

\noindent\textbf{Canny Detection.} Table~\ref{tab:canny_detection} confirms the same pattern. While Perception-VAR already dramatically improves F1 over ControlVAR (\eg, 17.64$\rightarrow$41.86 on $d16$), offline DPO yields marginal gains. Our online multi-scale DPO achieves the best F1 (52.15 / 53.60 for $d16$ / $d20$), driven by substantial recall improvements, demonstrating that online preference learning across the generation trajectory captures missing edges that final-scale-only optimization fails to correct.

\begin{figure*}[t]
    \centering    \includegraphics[width=0.95\linewidth]{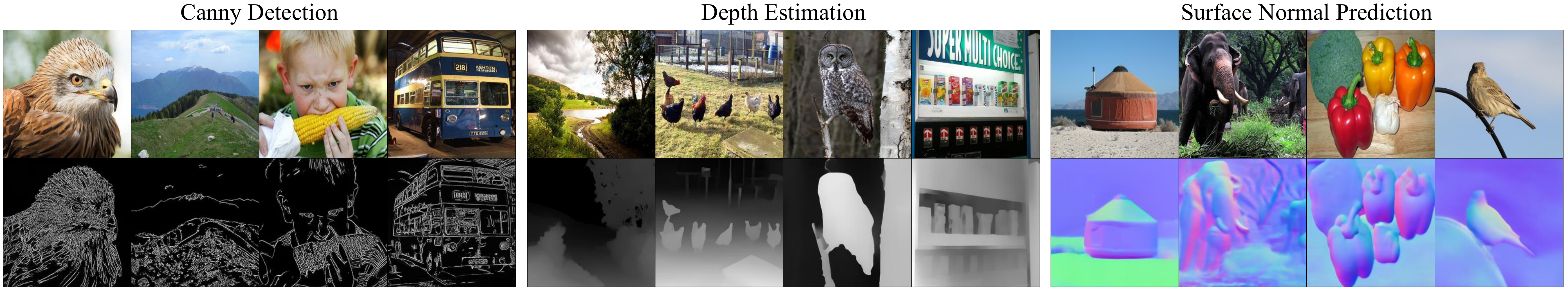}
    \caption{\textbf{Qualitative results.} The figure shows examples of Canny, Depth, and Normal tasks. RGB inputs are in the first and third rows; corresponding predictions are in the second and fourth rows.}
    \label{fig:visualization}
    \vspace{-1em}
\end{figure*}

\noindent\textbf{Visualization.} Fig~\ref{fig:visualization} provides qualitative results across three perception tasks, showing fine-grained and semantically consistent outputs conditioned on the input RGB image.

\begin{table}[t]
\centering
\caption{Per-image inference latency (ms) at 256$\times$256 resolution on three perception tasks.}
\label{tab:inference_speed}
\setlength\tabcolsep{4pt}
\resizebox{0.95\columnwidth}{!}{
\begin{tabular}{l|l|ccc}
\hline
Method & Backbone & Canny & Depth & Normal \\
\hline
ControlVAR & VAR-$d16$ & 259.1 & 259.9 & 260.0 \\
LVM & LLaMA & - & 395.3 & 399.8 \\
Perception-VAR & VAR-$d16$ & \textbf{168.8} & \textbf{166.5} & \textbf{169.1} \\
\hline
\end{tabular}
}
\vspace{-1em}
\end{table}

\noindent\textbf{Inference Speed.} Table~\ref{tab:inference_speed} reports per-image inference latency across three tasks at $256{\times}256$ resolution. Perception-VAR achieves approximately 168 ms per image, which is ${\sim}35\%$ faster than ControlVAR (${\sim}260$ ms) and ${\sim}58\%$ faster than LVM (${\sim}397$ ms). The speedup over ControlVAR stems from our lighter DINOv2-based conditioning, which avoids the heavier VQGAN encoding required by ControlVAR. Compared with LVM, which autoregressively decodes tokens one by one, Perception-VAR benefits from VAR's parallel next-scale decoding that requires only $K$ forward passes. This latency profile makes Perception-VAR a practical choice for latency-sensitive robotic perception pipelines.

\subsection{Real-World Benchmarks}
\noindent\textbf{Depth Estimation.} We evaluate Perception-VAR (VAR-$d16$) under both zero-shot (ZS) and fine-tuning (FT) settings on real-world datasets including ScanNet~\cite{dai2017scannet} and NYUv2~\cite{silberman2012indoor}. As shown in Table~\ref{tab:real_world}(a), even without any additional training, Perception-VAR (ZS) surpasses previous autoregressive models, achieving lower AbsRel on both ScanNet (0.989) and NYUv2 (0.871) compared with ControlVAR and LVM. After fine-tuning on Hypersim~\cite{roberts:2021}, which provides high-quality geometric annotations, Perception-VAR (FT) achieves the best results on both benchmarks, reducing AbsRel to 0.929 on ScanNet and 0.751 on NYUv2. These results indicate that our approach generalizes reliably from synthetic ImageNet supervision to challenging indoor depth estimation scenarios relevant to robotic navigation.

\noindent\textbf{Surface Normal Prediction.} We further assess real-world generalization on DIODE~\cite{vasiljevic2019diode} and IBIMS~\cite{koch2020comparison}. Perception-VAR (ZS) already yields competitive normal predictions, outperforming prior autoregressive models on DIODE Mean error (56.76 vs.\ 62.66 for ControlVAR) and achieving higher $30^\circ$ accuracy on IBIMS. With fine-tuning, Perception-VAR (FT) establishes a new state of the art among VAR-based methods, improving $30^\circ$ accuracy to 42.39\% on DIODE and 48.56\% on IBIMS. This consistent improvement across both zero-shot and fine-tuned settings demonstrates strong cross-domain robustness and highlights the model's ability to transfer perceptual reasoning to real, noisy environments encountered in robotic deployment.

\begin{table}[t]
\centering
\caption{Real-world evaluation on depth estimation and surface normal prediction.}
\scriptsize
\setlength{\tabcolsep}{3pt}
\renewcommand{\arraystretch}{1.05}
\resizebox{0.95\columnwidth}{!}{
\begin{tabular}{l|cc|cc}
\hline
\multicolumn{5}{c}{\textbf{(a) Depth Estimation}} \\
\hline
\multirow{2}{*}{Method} &
\multicolumn{2}{c|}{ScanNet~\cite{dai2017scannet}} &
\multicolumn{2}{c}{NYUv2~\cite{silberman2012indoor}} \\
\cline{2-5}
& AbsRel$\downarrow$ & $\delta_1\uparrow$ & AbsRel$\downarrow$ & $\delta_1\uparrow$ \\
\hline
ControlVAR~\cite{li2024controlvar} & 1.688 & 0.207 & 1.402 & 0.223 \\
LVM~\cite{bai2024sequential}       & 1.423 & 0.253 & 0.964 & 0.245 \\
Perception-VAR (ZS)                & 0.989 & 0.280 & 0.871 & 0.317 \\
Perception-VAR (FT)                & \textbf{0.929} & \textbf{0.325} & \textbf{0.751} & \textbf{0.368} \\
\hline
\multicolumn{5}{c}{\textbf{(b) Surface Normal Prediction}} \\
\hline
\multirow{2}{*}{Method} &
\multicolumn{2}{c|}{DIODE~\cite{vasiljevic2019diode}} &
\multicolumn{2}{c}{IBIMS~\cite{koch2020comparison}} \\
\cline{2-5}
& Mean$\downarrow$ & $30^\circ\uparrow$ & Mean$\downarrow$ & $30^\circ\uparrow$ \\
\hline
ControlVAR~\cite{li2024controlvar} & 62.66 & 21.65 & 53.84 & 31.37 \\
LVM~\cite{bai2024sequential}       & 60.98 & 25.76 & 49.37 & 37.84 \\
Perception-VAR (ZS)                & 56.76 & 33.81 & 47.40 & 47.65 \\
Perception-VAR (FT)                & \textbf{45.53} & \textbf{42.39} & \textbf{46.19} & \textbf{48.56} \\
\hline
\end{tabular}
}
\label{tab:real_world}
\vspace{-1em}
\end{table}

\subsection{Ablation Analysis}

\begin{table}[t]
\centering
\caption{Ablation study. (a)~Offline/online and final/multi-scale DPO. (b)~Preference metric. (c)~Condition encoder. All on VAR-$d16$.}
\label{tab:ablation_combined}
\setlength\tabcolsep{2.5pt}
\renewcommand{\arraystretch}{1.08}
\resizebox{0.95\columnwidth}{!}{
\begin{tabular}{l|cc|cc|cc}
\hline
\multicolumn{7}{c}{\textbf{(a) Offline/Online $\times$ Final/Multi-Scale}} \\
\hline
\multirow{2}{*}{Method} &
\multicolumn{2}{c|}{\textbf{Depth}} &
\multicolumn{2}{c|}{\textbf{Normal}} &
\multicolumn{2}{c}{\textbf{Canny}} \\
\cline{2-7}
& $\delta_1\uparrow$ & AbsRel$\downarrow$ &
Mean$\downarrow$ & $30^\circ\uparrow$ &
Recall$\uparrow$ & F1$\uparrow$ \\
\hline
Off--Final & 0.471 & 0.714 & 21.59 & 76.70 & 42.68 & 42.52 \\
Off--Multi & 0.472 & 0.702 & 20.32 & 79.00 & 42.30 & 42.51 \\
On--Final  & 0.486 & \textbf{0.631} & 19.24 & 81.34 & 70.50 & 50.67 \\
On--Multi  & \textbf{0.504} & 0.686 & \textbf{18.76} & \textbf{82.14} & \textbf{71.33} & \textbf{53.60} \\
\hline
\multicolumn{7}{c}{\textbf{(b) Preference Metric}} \\
\hline
\multirow{2}{*}{Metric} & \multicolumn{2}{c|}{\textbf{Depth}} & \multicolumn{2}{c|}{\textbf{Normal}} & \multicolumn{2}{c}{\textbf{Canny}} \\
\cline{2-7}
& $\delta_1\uparrow$ & AbsRel$\downarrow$ & Mean$\downarrow$ & $30^\circ \uparrow$ & Recall$\uparrow$ & F1$\uparrow$ \\
\hline
Logits  & 0.453 & 0.715 & 21.22 & 77.53 & 42.88 & 41.08 \\
MSE     & 0.478 & 0.705 & 21.09 & 72.47 & 61.43 & 48.56 \\
Task    & \textbf{0.504} & \textbf{0.686} & \textbf{18.76} & \textbf{82.14} & \textbf{71.15} & \textbf{52.15} \\
\hline
\multicolumn{7}{c}{\textbf{(c) Condition Encoder}} \\
\hline
\multirow{2}{*}{Encoder} & \multicolumn{2}{c|}{\textbf{Depth}} & \multicolumn{2}{c|}{\textbf{Normal}} & \multicolumn{2}{c}{\textbf{Canny}} \\
\cline{2-7}
& $\delta_1\uparrow$ & AbsRel$\downarrow$ & Mean$\downarrow$ & $30^\circ \uparrow$ & Recall$\uparrow$ & F1$\uparrow$ \\
\hline
VQGAN   & 0.352 & 0.878 & 28.47 & 63.51 & 39.47 & 39.67 \\
DINOv2-S  & \textbf{0.396} & \textbf{0.735} & \textbf{22.66} & \textbf{74.78} & \textbf{42.05} & \textbf{41.86} \\
\hline
\end{tabular}
}
\vspace{-1.5em}
\end{table}

\noindent\textbf{Online \vs Offline.} Table~\ref{tab:ablation_combined}(a) shows that online DPO consistently outperforms offline DPO across all tasks. With final-scale supervision, switching from offline to online improves $\delta_1$ from 0.471 to 0.486 for depth, reduces normal mean error from 21.59 to 19.24, and boosts Canny F1 from 42.52 to 50.67. This substantial gap arises because offline DPO relies on a static preference dataset, causing the reference model to become increasingly misaligned as the policy improves. In contrast, online DPO refreshes the reference model each epoch and re-samples trajectories, ensuring that preference pairs remain representative to prevent preference drift and yield more stable optimization.

\noindent\textbf{Final \vs Multi-Scale.} Multi-scale supervision yields consistent improvements over final-scale-only optimization by injecting structural guidance at intermediate decoding stages. Comparing Off--Final to Off--Multi, adding intermediate rewards reduces normal mean error from 21.59 to 20.32 and improves $30^\circ$ accuracy from 76.70\% to 79.00\%, indicating multi-scale feedback corrects early geometric mistakes. The greatest gains emerge when multi-scale supervision is combined with online updating: On--Multi achieves the best depth accuracy ($\delta_1{=}0.504$), lowest normal error (18.76), and highest Canny F1 (53.60), outperforming On--Final on all metrics. This confirms that explicitly supervising intermediate layout decisions---such as depth ordering and surface orientation---leads to more coherent generation trajectories.

\noindent\textbf{Preference Metric.} Table~\ref{tab:ablation_combined}(b) compares three preference signals: model confidence (Logits), reconstruction loss (MSE), and task-specific metrics (Task). Logits-based preferences show modest gains over the SFT baseline but fail to capture perceptual quality, as high-likelihood token sequences do not guarantee geometrically accurate outputs. MSE-based preferences offer better alignment for depth ($\delta_1{=}0.478$) and significantly boost Canny recall (61.43), yet remain suboptimal for normals ($30^\circ{=}72.47\%$) since pixel-wise error does not directly reflect angular accuracy. Task-specific metrics consistently achieve the best results across all three tasks by directly measuring the perceptual quantities of interest, providing the most targeted and effective supervision signal.

\noindent\textbf{Condition Encoder.} Table~\ref{tab:ablation_combined}(c) compares DINOv2-s with VQGAN as the condition encoder. Replacing VQGAN with DINOv2-s yields substantial improvements on every metric: $\delta_1$ increases from 0.352 to 0.396, normal mean error decreases from 28.47 to 22.66, and Canny F1 rises from 39.67 to 41.86. These results indicate that VQGAN's reconstruction-oriented features lack the mid-level semantic understanding required for perception tasks. DINOv2's self-supervised pre-training captures rich structural cues that provide stronger conditioning signals for coarse-to-fine perception map generation, particularly benefiting tasks that demand geometric accuracy such as depth and surface normals.
\section{Conclusion}
We present Perception-VAR, a visual autoregressive framework for low-level image perception targeting robotic applications. By integrating multi-scale DINOv2-based conditioning and an online multi-scale DPO algorithm with region-global perceptual rewards, our method corrects early structural errors and refines later-scale details through trajectory-level preference learning. Experiments on depth estimation, surface normals, and canny detection confirm consistent improvements over autoregressive baselines on both ImageNet and real-world benchmarks (ScanNet, NYUv2, DIODE, IBIMS), while maintaining efficient inference suitable for deployment on robotic platforms. Despite these improvements, the framework still inherits the original VAR decoder and a fixed ten-scale generation schedule, which may limit adaptability for perception-specific objectives. Future work may explore perception-aware decoder designs, dynamically selecting or adapting scales for more flexible trajectory modeling, and evaluating deployment on physical robotic systems in real-time settings.






\section*{ACKNOWLEDGMENT}
This research was supported in part by Bosch Center for Artificial Intelligence, the National Science Foundation under Grant No. 2502050, and the National Institutes of Health under Award No. R16GM159146. The content is solely the responsibility of the authors and does not necessarily represent the official views of the funding agencies.


\bibliographystyle{ieeetrans}
\bibliography{main}

\end{document}